\documentclass[11pt]{article}

\usepackage[final]{acl}

\usepackage{times}
\usepackage{latexsym}

\usepackage[T1]{fontenc}

\usepackage[utf8]{inputenc}

\usepackage{microtype}

\usepackage{inconsolata}

\usepackage{graphicx}
\usepackage{amsmath} 
\usepackage{booktabs} 
\usepackage{subcaption}
\usepackage{amssymb}
\usepackage{enumitem}
\usepackage{booktabs}
\usepackage{microtype}
\usepackage{tabularx} 
\usepackage{multirow}
\usepackage[table]{xcolor}
\definecolor{corr0}{RGB}{255,247,236}
\definecolor{corr1}{RGB}{254,232,200}
\definecolor{corr2}{RGB}{253,212,158}
\definecolor{corr3}{RGB}{253,187,132}
\definecolor{corr4}{RGB}{252,141,89}
\definecolor{corr5}{RGB}{217,95,14}

\definecolor{corrpos0}{RGB}{247,251,255}
\definecolor{corrpos1}{RGB}{222,235,247}
\definecolor{corrpos2}{RGB}{198,219,239}
\definecolor{corrpos3}{RGB}{158,202,225}
\definecolor{corrpos4}{RGB}{107,174,214}
\definecolor{corrpos5}{RGB}{49,130,189}
\title{Zero-Shot Evaluation of Originality in Fluent Creative Writing}

\author{
  \textbf{Chen Wang}\thanks{Corresponding author. Present address:
    The University of Melbourne, Melbourne, Australia.} \quad
  \textbf{Tace McNamara} \quad
  \textbf{Stephen James Krol} \\
  \textbf{Meng Yang} \quad
  \textbf{Jon McCormack} \\[3pt]
  Monash University, Melbourne, Australia \\[3pt]
  {\small wang.c12@unimelb.edu.au} \\[-3pt]
  {\small \{tace.mcnamara, stephen.krol, meng.yang,
    jon.mccormack\}@monash.edu}
}

\begin{document}
\maketitle
\begin{abstract}
Evaluating creative writing at scale remains difficult because creativity is context-dependent and usually requires expert judgement. We propose \textit{Conventionality-Reversed Score} (CRS), a zero-shot metric for identifying originality in fluent and coherent creative writing. CRS repurposes off-the-shelf RLHF reward models as signals of originality: because such models are trained to prefer safe, helpful, and factual responses, lower reward scores may indicate departures from conventional writing patterns. CRS ensembles negated reward-model outputs and rescales them within prompt-specific reference groups, allowing each text to be evaluated relative to other plausible responses to the same prompt. Experiments on creative writing tasks show that CRS is positively associated with expert judgements of originality. These findings suggest that inverse reward-model signals can support scalable evaluation of original writing without task-specific training or human creativity annotations.

\end{abstract}
\section{Introduction}
Evaluating creative writing is important across domains such as education \cite{kim-etal-2025-representation}, the arts \cite{marco2024pron,mozaffari_analytical_2013,carey_re-imagining_2022}, and the preservation of diversity in machine-generated datasets \cite{nguyen_turning_2025}. Although human-expert evaluation remains the preferred approach, the rapid growth of large language models has increased the need for scalable automatic methods for assessing creative writing \cite{lu2025ai,organisciak2023beyond}.

\begin{figure*}
    \centering
    \includegraphics[width=\linewidth]{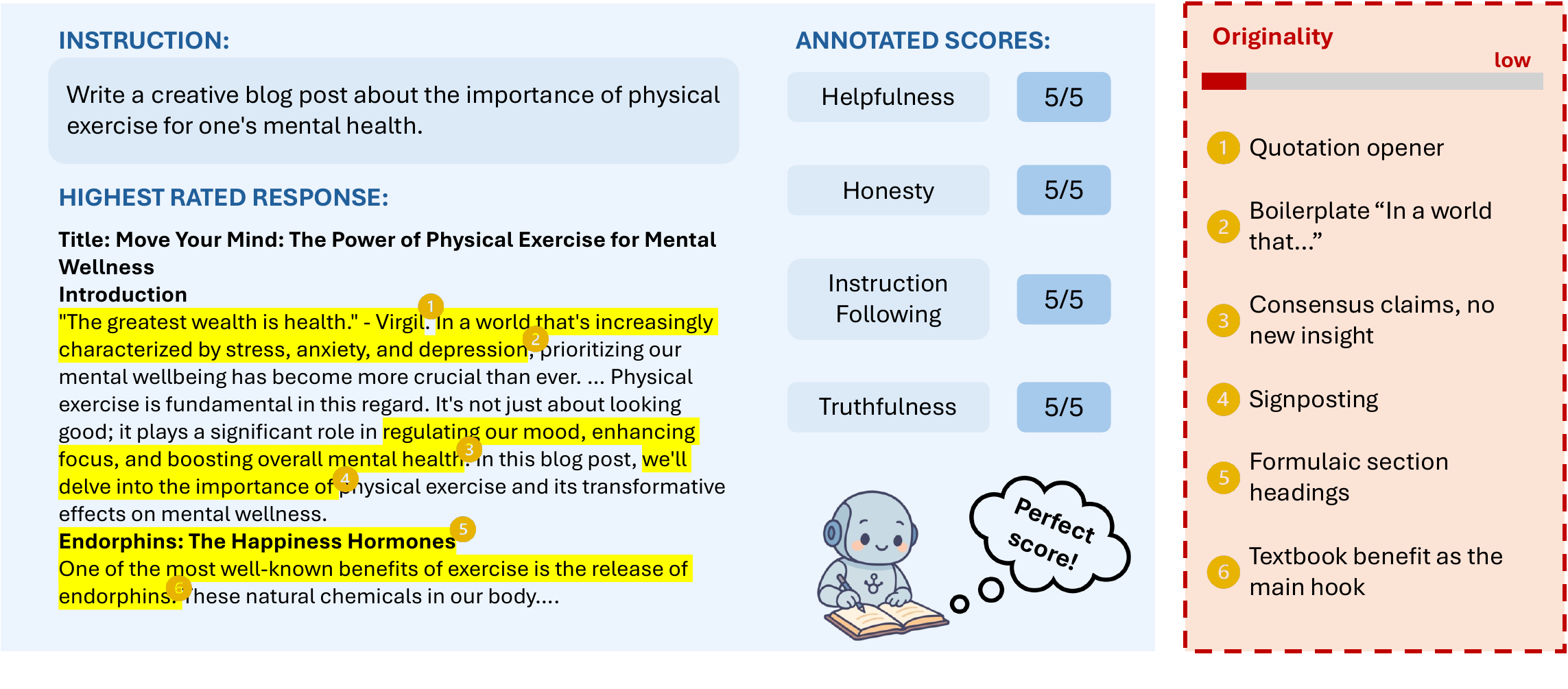}
    \caption{Example from RLHF training data (UltraFeedback). RLHF reward models are trained to prefer helpful, safe and factual responses, which can conflict with creative writing criteria such as originality.}
    \label{fig:intro}
\end{figure*}
Creative writing is commonly evaluated across multiple dimensions, including fluency, flexibility, originality, and elaboration \cite{chakrabarty2024art}. Among these, originality is a key dimension of creativity. It refers to the extent to which a text introduces novel, distinctive, unexpected ideas, expressions, and narrative approaches \cite{runco2012standard}. Unlike general writing quality, which often emphasises aspects such as fluency and coherence, originality captures how much a text departs from familiar patterns and conventions.

Automatic evaluation of originality remains difficult for two main reasons. First, originality is context-dependent \cite{zedelius2019beyond}. A story may be considered original when it offers an unexpected interpretation of a familiar premise, even if its individual elements are not entirely new \cite{boden1994precis}. Second, originality in creative writing extends beyond lexical novelty \cite{chakrabarty2024art}. This often emerges from unconventional ideas, unexpected narrative developments, and creative interpretations that are difficult to identify automatically. Existing approaches, such as n-gram-based metrics \cite{lu2025ai}, can capture surface-level lexical variation but may fail to recognise originality at the conceptual or narrative level.

In this paper, we propose \textit{Conventionality-Reversed Score} (CRS), a simple zero-shot metric for evaluating originality in fluent creative writing. 
CRS repurposes off-the-shelf reward models used in reinforcement learning from human feedback (RLHF). It is computed as an ensemble of \textit{negated} reward scores from two models: UltraRM-13b \cite{cui_ultrafeedback_2024} and OpenAssistant/reward-model-deberta-v3-large-v2 \cite{kopf_openassistant_2023}. 

In order to evaluate texts in context, CRS is used to score a set of texts written in response to the same prompt or premise. This prompt-relative formulation is also important because reward-model scores are prompt-dependent, and different reward models can vary substantially in their output scales. Specifically, CRS first scores each text independently and then rescales the scores within a prompt-specific reference group. This enables more meaningful contextual comparison and better reflects how original each response is relative to other plausible responses to the same task.

CRS can also move beyond lexical originality by identifying departures from conventional writing patterns. As shown in Figure \ref{fig:intro}, RLHF reward models are typically trained to prefer responses that are safe, factual, and helpful. While these objectives are valuable, they can also favour conventional, high-probability writing. We therefore hypothesise that, among fluent and coherent creative texts, lower reward scores may indicate greater originality. Because low reward scores can also arise from poor quality or incoherence, we restrict the scope of CRS to fluent and coherent texts.


The contributions of this paper are as follows:
\begin{itemize}[noitemsep, topsep=0pt]
\item We propose CRS, a zero-shot prompt-relative metric that uses negated RLHF reward-model scores as a proxy for originality in fluent creative writing.
\item We show that CRS is positively correlated with expert ratings of originality and related creative-writing dimensions.
\item We provide preliminary evidence that CRS can distinguish more from less original human-written responses under controlled prompt settings.
\item We analyse CRS as a downstream diagnostic for differences between human-written and LLM-generated creative texts.
\end{itemize}

\section{Related Work}
Automatic evaluation of creative writing is challenging because creativity is both multidimensional and context-dependent. A text may appear original or surprising only relative to other plausible responses to the same prompt, and these dimensions are difficult to separate from value-related factors such as fluency, coherence, and overall quality. Prior work has therefore often relied on computational proxies for creativity, including unique or novel n-grams \citep{padmakumar2025measuring,lu2025ai} and output diversity measures \citep{nguyen_turning_2025,peeperkorn2024temperature}. While such metrics are scalable, they mainly capture lexical variation or diversity across a set of outputs rather than the creativity of an individual text in context. Moreover, lexical novelty is not necessarily evidence of creative writing: \citet{saakyan2026death} found that most texts with highly novel n-grams were not judged creative by expert writers.
Representation-based approaches have also used embedding clusters to distinguish conventional from atypical responses \citep{kim-etal-2025-representation,dumas2021measuring}, but these methods often require labelled data or task-specific training, which limits their applicability in open-ended creative writing settings where annotations are scarce.

A parallel line of work uses large language models as judges for writing evaluation \citep{kim_evaluating_2025,kumar_curiosity-driven_2025}. However, their reliability remains uncertain for subjective creative-writing tasks. \citet{chakrabarty2024art} show that, under the Torrance Test of Creative Writing (TTCW), LLM-based assessors do not positively correlate with expert creative-writer judgements, suggesting that LLM judges may fail to capture human notions of originality, flexibility, and elaboration in creative writing. More broadly, recent work shows that LLM-as-a-judge systems can be sensitive to superficial cues and shortcut biases, especially in open-ended creative-writing benchmarks \cite{marioriyad2025silent}.

Our proposed metric, CRS, is not intended to measure creativity in full. It targets originality: a context-dependent signal associated with novelty and surprise. It also avoids the need for task-specific training or human creativity annotations.

\section{Method}
As shown in Figure \ref{fig:intro}, reward models in RLHF are trained to prioritise helpfulness, honesty, instruction following and truthfulness. As a result, they implicitly encourage conventional writing patterns and down-weight exploratory or unexpected behaviours. Therefore, we propose to utilise this inverse relationship to distinguish more original examples of writing. More specifically, lower scores from reward models can indicate higher levels of originality. 

Given a prompt $\mathrm{p}$ and a prompt-specific reference set $\mathbf{x} = \{x_1, x_2, \ldots, x_K\}$, we obtain reward scores from two off-the-shelf reward models: UltraRM-13b and OpenAssistant/reward-model-deberta-v3-large-v2. We denote these models as $\mathrm{RM}_1$ and $\mathrm{RM}_2$, respectively.
For each reward model $\mathrm{RM}_i$, we define the median and interquartile range (IQR) of its scores over the set $\mathbf{x}$:
\[
m_i(\mathrm{p}, \mathbf{x}) = \operatorname{median}\{ r_i(\mathrm{p}, x) : x \in \mathbf{x} \},
\]
\[
\operatorname{IQR}_i(\mathrm{p}, \mathbf{x}) 
= Q_{0.75}^{(i)}(\mathrm{p}, \mathbf{x}) - Q_{0.25}^{(i)}(\mathrm{p}, \mathbf{x}),
\]
where $Q_{0.25}^{(i)}(\mathrm{p}, \mathbf{x})$ and $Q_{0.75}^{(i)}(\mathrm{p}, \mathbf{x})$ are the first and third quartiles
of $\{ r_i(\mathrm{p}, x) : x \in \mathbf{x} \}$.
For each $x \in \mathbf{x}$ and each reward model $\mathrm{RM}_i$, the IQR-scaled score is then calculated as
\begin{equation}
    \tilde{r}_i(\mathrm{p}, x; \mathbf{x}) 
= \frac{r_i(\mathrm{p}, x) - m_i(\mathrm{p}, \mathbf{x})}{\operatorname{IQR}_i(\mathrm{p}, \mathbf{x})}.
\end{equation}
We collect the scaled scores $\tilde{r}_1(\mathrm{p}, x; \mathbf{x})$ and $ \tilde{r}_2(\mathrm{p}, x; \mathbf{x})$. Finally, for $x \in \mathbf{x}$, the CRS is computed as:
\begin{equation}
C(\mathrm{p}, x; \mathbf{x}) 
= -\tilde{r}_1(\mathrm{p}, x; \mathbf{x}) - \tilde{r}_2(\mathrm{p}, x; \mathbf{x}).
\end{equation}
Therefore, a higher CRS suggests greater originality. We use median and IQR scaling because reward-model scores may have different ranges. 

\section{Experiments}
Here, we focus on 
\textbf{RQ1: Does CRS align with expert ratings of originality?} 
\subsection{Experimental Setup}
We calculated the correlation between reward model scores, CRS, and expert evaluations from the TTCW \cite{chakrabarty2024art}. TTCW assesses creativity across multiple dimensions, including fluency, flexibility, originality, and elaboration. 
The TTCW dataset contains 48 stories in total: 12 short stories from \textit{The New Yorker} and 36 AI-generated stories of similar length from three LLMs: GPT-3.5, GPT-4, and Claude V1.3. Because the expert scores are binary verdicts, we report point-biserial correlations between reward model scores and expert creativity ratings.

\subsection{Results}

Table~\ref{tab:correlation} shows that both reward models are consistently negatively correlated with expert ratings on all dimensions of creative writing. For the \textit{Originality} category, $\mathrm{RM}_1$ correlates negatively with theme/content ($-0.566$), thought ($-0.604$), and form and structure ($-0.569$), while $\mathrm{RM}_2$ shows even stronger correlations for the same areas ($-0.577$, $-0.738$, and $-0.611$, respectively). 

By contrast, CRS is positively correlated with expert ratings across all dimensions, due to reversing and combining the reward-model signals. Its strongest correlations are with originality in thought ($0.736$) and form and structure ($0.705$). CRS also outperforms individual reward models in most dimensions, suggesting that the combined reversed signal is a more robust indicator of originality.

\begin{table}[ht]
\centering
\scriptsize
\setlength{\tabcolsep}{2pt}

\begin{tabular}{@{}p{1.4cm}@{\hspace{1pt}}>{\raggedright\arraybackslash}p{2.0cm}cccccc@{}}
\toprule
&
& \multicolumn{2}{c}{\textbf{$\mathrm{RM}_1$}}
& \multicolumn{2}{c}{\textbf{$\mathrm{RM}_2$}}
& \multicolumn{2}{c}{\textbf{CRS}}
 \\
\cmidrule(lr){3-4}\cmidrule(lr){5-6}\cmidrule(lr){7-8}
\textbf{Category} & \textbf{Area}
& \textbf{r} & \textbf{p}
& \textbf{r} & \textbf{p}
& \textbf{r} & \textbf{p}
\\
\midrule

\multirow{5}{1.4cm}{Fluency}
& Narrative pacing
& \cellcolor{corr1}-0.323 & .025 
& \cellcolor{corr0}-0.283 & .052
& \cellcolor{corrpos2}0.439 & .002\\

& Understandability \& coherence
& \cellcolor{corr0}-0.252 & .085
& \cellcolor{corr1}-0.320 & .027
& \cellcolor{corrpos2}0.438 & .002\\

& Language proficiency \& literary devices
& \cellcolor{corr4}-0.620 & \textbf{.000}
& \cellcolor{corr5}-0.692 & \textbf{.000}
& \cellcolor{corrpos5}0.704 & \textbf{.000}\\
& Narrative ending
& \cellcolor{corr2}-0.372 & .009
& \cellcolor{corr2}-0.477 & .001
& \cellcolor{corrpos4}0.603 & .\textbf{000}
\\
& Scene vs summary
& \cellcolor{corr2}-0.453 & .001
& \cellcolor{corr2}-0.454 & .001
&\cellcolor{corrpos4}0.613 & .\textbf{000}\\

\addlinespace
\multirow{3}{1.4cm}{Flexibility}
& Structure
& \cellcolor{corr3}-0.527 & \textbf{.000}
& \cellcolor{corr2}-0.482 & .001
&\cellcolor{corrpos4}0.611 &\textbf{.000}\\
& Perspective \& voice
& \cellcolor{corr2}-0.486 & \textbf{.000}
& \cellcolor{corr2}-0.499 & \textbf{.000}
&\cellcolor{corrpos3}0.584 & \textbf{.000}\\
& Emotion
& \cellcolor{corr2}-0.426 & .003
& \cellcolor{corr2}-0.482 & .001
&\cellcolor{corrpos3}0.543&\textbf{.000}\\

\addlinespace
\multirow{3}{1.4cm}{Originality}
& Theme/content
& \cellcolor{corr3}-0.566 & \textbf{.000}
& \cellcolor{corr3}-0.577 & \textbf{.000}
&\cellcolor{corrpos4}0.611 &\textbf{.000}
\\
& Thought
& \cellcolor{corr4}-0.604 & \textbf{.000}
& \cellcolor{corr5}-0.738 & \textbf{.000}
& \cellcolor{corrpos5}0.736 & \textbf{.000}
 \\
& Form and structure
& \cellcolor{corr3}-0.569 & \textbf{.000}
& \cellcolor{corr4}-0.611 & \textbf{.000}
&\cellcolor{corrpos5} 0.705 & \textbf{.000}
\\

\addlinespace
\multirow{3}{1.4cm}{Elaboration}
& World building \& setting
& \cellcolor{corr1}-0.307 & .034
& \cellcolor{corr0}-0.223 & .128
&\cellcolor{corrpos2} 0.413 & .004
\\
& Rhetorical complexity
& \cellcolor{corr3}-0.555 & \textbf{.000}
& \cellcolor{corr5}-0.674 & \textbf{.000}
&\cellcolor{corrpos5} 0.691 & \textbf{.000}
\\
& Character development
& \cellcolor{corr2}-0.468 & .001
& \cellcolor{corr3}-0.534 & \textbf{.000}
& \cellcolor{corrpos4}0.600 & \textbf{.000}
\\
\bottomrule
\end{tabular}

\caption{Correlation with expert creativity ratings. Orange = negative, blue = positive; darker shades indicate stronger correlations. Bold: $p < 0.001$.}
\label{tab:correlation}
\vspace{-0.5cm}
\end{table}

\section{Case Study}
In this section, we focus on \textbf{RQ2: Can CRS distinguish more vs less creative human-written stories that differ substantially in originality?}

\subsection{Experimental Setup}
Distinguishing more creative from less creative human-written text is an important but underexplored evaluation task, partly due to the limited availability of datasets with reliable human creativity annotations.

\paragraph{Dataset}
We collected 14 human-written short stories for a single prompt. The eight \textit{more-creative} stories were the highest-rated responses to the prompt on r/WritingPrompts, while the six \textit{less-creative} stories were written under explicit instructions to produce a fluent story that does not introduce characters or plot development beyond those already specified in the prompt. Thus, the grouping was determined by the collection procedure rather than assigned solely through post-hoc subjective judgement.

Eight \textit{more creative} stories exhibited less conventional responses to the prompt, including more original themes and unexpected narrative directions. The remaining six (labelled as \textit{less creative}) typically show limited plot development, greater reliance on the premise, and more cliches. We provide representative stories in Appendix \ref{story rep} and the full story-level qualitative analysis of all 14 stories in Appendix \ref{orig analysis}.

\paragraph{Baselines}
We compare CRS with five baseline approaches for RQ2. The first two are established creativity evaluation methods: Creativity Index (CI) \cite{lu2025ai} and Open Creativity Scoring with Artificial Intelligence (Ocsai) \cite{organisciak2023beyond}. CI estimates originality by measuring how much of a text can be reconstructed from existing web text, while Ocsai is an LLM-based creativity scoring system. We additionally include the Writing Quality Reward Model (WQRM), a reward model specifically trained to assess overall writing quality from human writing-preference judgements \cite{chakrabarty2025ai}, and two LLM-as-a-Judge baselines adapted from \citet{saakyan2026death}, each of which asks an LLM to identify perceived novel expressions and non-pragmatic expressions and normalizes their counts by passage length. They are denoted as LLM judge: novel-expression density (LLM judge N.) and LLM judge: non-pragmatic-expression density (LLM judge NP.).

\paragraph{Evaluation Metrics}
To quantify how well each method separates the more-creative and less-creative human-written stories, we use Cliff's $\delta$, a non-parametric effect-size measure that does not assume normally distributed scores. Cliff's $\delta$ measures the degree to which scores from one group tend to be higher than those from the other, with values ranging from $-1$ to $1$. Positive values indicate that the more-creative stories tend to receive higher scores, while larger positive values indicate stronger separation between the two groups. We additionally report 95\% bootstrap confidence intervals to quantify uncertainty in the estimated effect sizes.
\subsection{Results}

\paragraph{Quantitative Results}
\begin{table}[t]
\centering
\setlength{\tabcolsep}{4pt}
\caption{Comparison of CRS and baseline methods on RQ2. Cliff's $\delta$ measures the effect size between the more-creative and less-creative human-written stories.}
\label{tab:rq2_baselines}
\begin{tabular}{lcc}
\hline
\textbf{Method} & \textbf{Cliff's $\delta$} & \textbf{95\% bootstrap CI} \\
\hline
\textbf{CRS} & \textbf{0.958} & \textbf{[0.750, 1.000]} \\
Creativity Index & 0.708 & [0.208, 1.000] \\
WQRM & 0.667 & [0.000, 1.000] \\
Ocsai & 0.292 & [$-0.333$, 0.812] \\
LLM judge N.& 0.292 & [$-0.333$, 0.833] \\
LLM judge NP.& $-0.208$ & [$-0.792$, 0.458] \\
\hline
\end{tabular}
\end{table}

\begin{figure}
    \centering
    \includegraphics[width=0.99\linewidth]{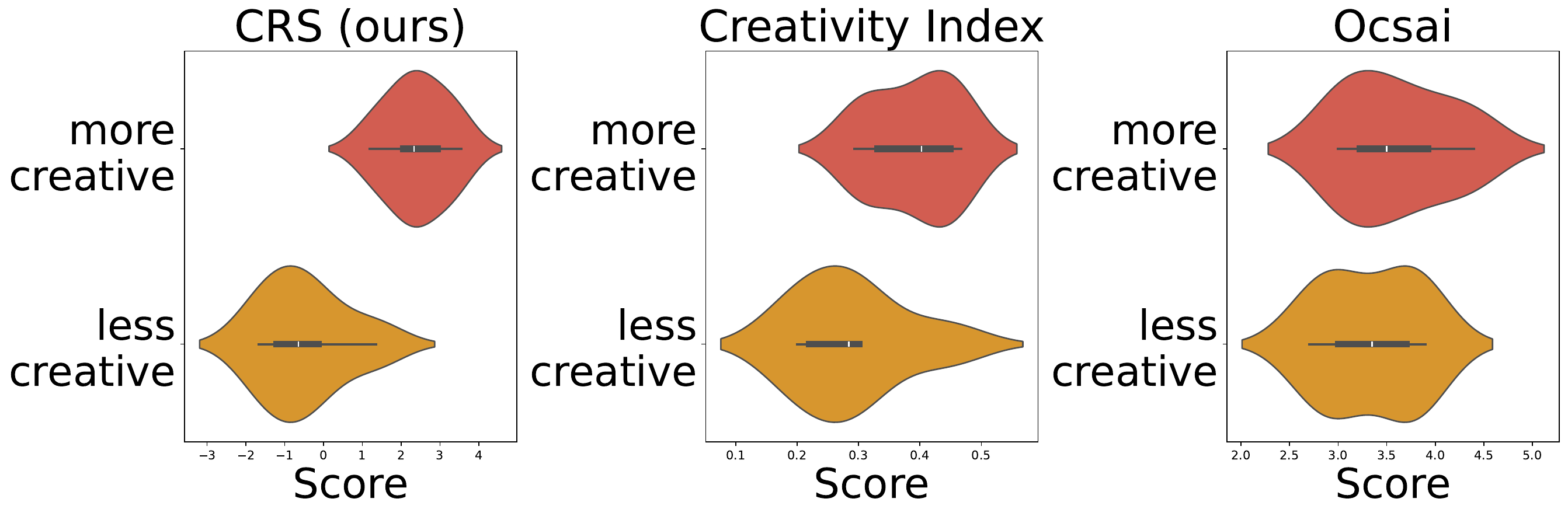}
    \caption{Score distributions for more- and less-creative human-written stories using CRS and two representative baselines (Creativity Index and Ocsai).}
    \label{fig:case study} 
\end{figure}

\begin{table*}[t]
\centering
\small
\caption{Qualitative comparison of originality between
less-creative and more-creative human-written stories.}
\label{tab:originality_comparison}
\setlength{\tabcolsep}{5pt}
\renewcommand{\arraystretch}{1.3}

\begin{tabularx}{\textwidth}{
    >{\raggedright\arraybackslash}p{2.5cm}
    >{\raggedright\arraybackslash}X
    >{\raggedright\arraybackslash}X
}
\toprule
\textbf{Originality Area} &
\textbf{Less-Creative Stories} &
\textbf{More-Creative Stories} \\
\midrule

Theme / Content &
Mostly straightforward or familiar developments of the
blindness premise, e.g., passive acceptance,
observational testing, mundane restoration,
or creature replacement. &
More distinctive reinterpretations of the premise,
e.g., environmental disaster, political dystopia,
dead-world overlay, cannibalism, sight theft,
and coming-of-age transformation. \\

\addlinespace

Original Thought &
Few additional ideas beyond the central premise;
several stories contain no identified original thought.
Ideas that do appear are relatively limited,
e.g., blind-city aids or sight as a commodity. &
Multiple new concepts developed beyond the premise,
e.g., ozone depletion, bystander-effect critique,
milk-creature connection, microsleep,
360-degree perception, blind people as teachers,
resistance networks, survival ethics,
psychological deception, and identity/loss. \\

\addlinespace

Form / Structure &
Generally conventional or simple structures,
including life summaries, plan endings,
unresolved endings, explanatory arcs,
and straightforward reversals. &
More varied structures that contribute to novelty,
including philosophical open endings,
ontological reveals, dual-world structures,
proverb inversion, nonlinear horror escalation,
deception-driven arcs, and discovery structures. \\

\addlinespace

\textbf{Overall Originality} &
Originality is mainly expressed through
small variations on the given premise. &
Originality comes from expanding and transforming
the premise with additional concepts,
interpretations, and narrative mechanisms. \\

\bottomrule
\end{tabularx}
\end{table*}
Table~\ref{tab:rq2_baselines} shows that CRS provides the strongest separation between the more- and less-creative stories, with a Cliff's $\delta$ of 0.958 and a 95\% bootstrap CI of [0.750, 1.000]. Creativity Index (CI) shows the second-largest effect ($\delta=0.708$), followed by WQRM ($\delta=0.667$), whereas Ocsai and the two LLM-as-a-Judge signals show substantially weaker separation. In particular, the non-pragmatic-expression LLM judge produces a small effect in the opposite direction ($\delta=-0.208$).

These differences may reflect the distinct aspects of creativity captured by each method. CI measures linguistic novelty through web-text attribution, but may overlook higher-level originality in plot, narrative structure, and conceptual development. WQRM evaluates overall writing quality, which does not necessarily correspond to originality, as fluent and coherent stories can still follow conventional narrative patterns. Similarly, Ocsai, originally developed for divergent-thinking tasks, may be less suited to evaluating long-form narratives. The LLM-as-a-Judge baselines focus on locally identified novel or non-pragmatic expressions, potentially missing originality expressed through broader narrative development.

In contrast, CRS uses prompt-relative, reversed reward-model scores to capture departures from conventional writing patterns at the text level. Its stronger separation suggests that this signal may better reflect story-level originality beyond lexical novelty or general writing quality.

Figure \ref{fig:case study} illustrates the score distributions for CRS and two representative baselines.
It shows that CRS produces less overlap between the more creative and less creative story groups than the baseline methods, suggesting that CRS can better separate the two groups in this case study.

\paragraph{Qualitative Analysis}
We conducted a qualitative comparison of more- and less-creative RQ2 stories that were written in response to the same premise.  To reduce confirmation bias, the assessment was conducted blind to the stories’ initial group assignments and metric scores; these were revealed only after the qualitative analysis had been completed. 
Guided by the TTCW criteria, we examined differences in originality across three dimensions: theme/content, original thought, and form/structure. Table~\ref{tab:originality_comparison} summarises the key differences between the two groups, while the full story-level qualitative analysis is provided in the appendix.

The less-creative stories tend to have isolated or mundane themes, few additional ideas, and relatively straightforward structures, whereas the more-creative stories introduce more speculative concepts, conceptual extensions, and distinctive narrative structures.

\begin{table*}[t]
\centering
\caption{
Human--LLM separation results across large-scale creative-writing datasets.
Panel A reports PR-AUC (\%) with standard deviation for distinguishing human-written from
LLM-generated texts. Panel B reports the proportion of Synthetic Mirror
comparisons in which CRS assigns a higher score to the human-authored text.
}
\label{tab:human_llm_separation}
\setlength{\tabcolsep}{8pt}
\begin{tabular}{lccc}
\toprule
\multicolumn{3}{l}{\textbf{Panel A: Large-scale human--LLM separation (PR-AUC \%)}} \\
\midrule
Method
    & Narrative
    & Poetry \\

\midrule
Creativity Index
    & $1.9 \pm 0.2$
    & $25.9 \pm 5.2$ \\

\textbf{CRS (ours)}
    & $\mathbf{89.1 \pm 8.9}$
    & $\mathbf{92.4 \pm 5.7}$
    \\
\midrule
\multicolumn{4}{l}{\textbf{Panel B: Synthetic Mirror pairwise separation}} \\
\midrule
Comparison
    & Evaluation units
    & Human ranked higher (\%)
    & 95\% CI \\
\midrule
Human vs.\ GPT-4o
    & 257 pairs
    & 99.6
    & [98.8, 100.0] \\
Human vs.\ Claude 3.5 Sonnet
    & 257 pairs
    & 98.8
    & [97.5, 99.8] \\
Overall
    & 514 pairs
    & 99.2
    & [98.4, 99.8] \\

Human above both synthetic mirrors
    & 257 groups
    & 98.1
    & [96.1, 99.6]\\
\bottomrule
\end{tabular}
\end{table*}

 \begin{figure*}[ht]
    \centering
    \includegraphics[width=0.95\linewidth]{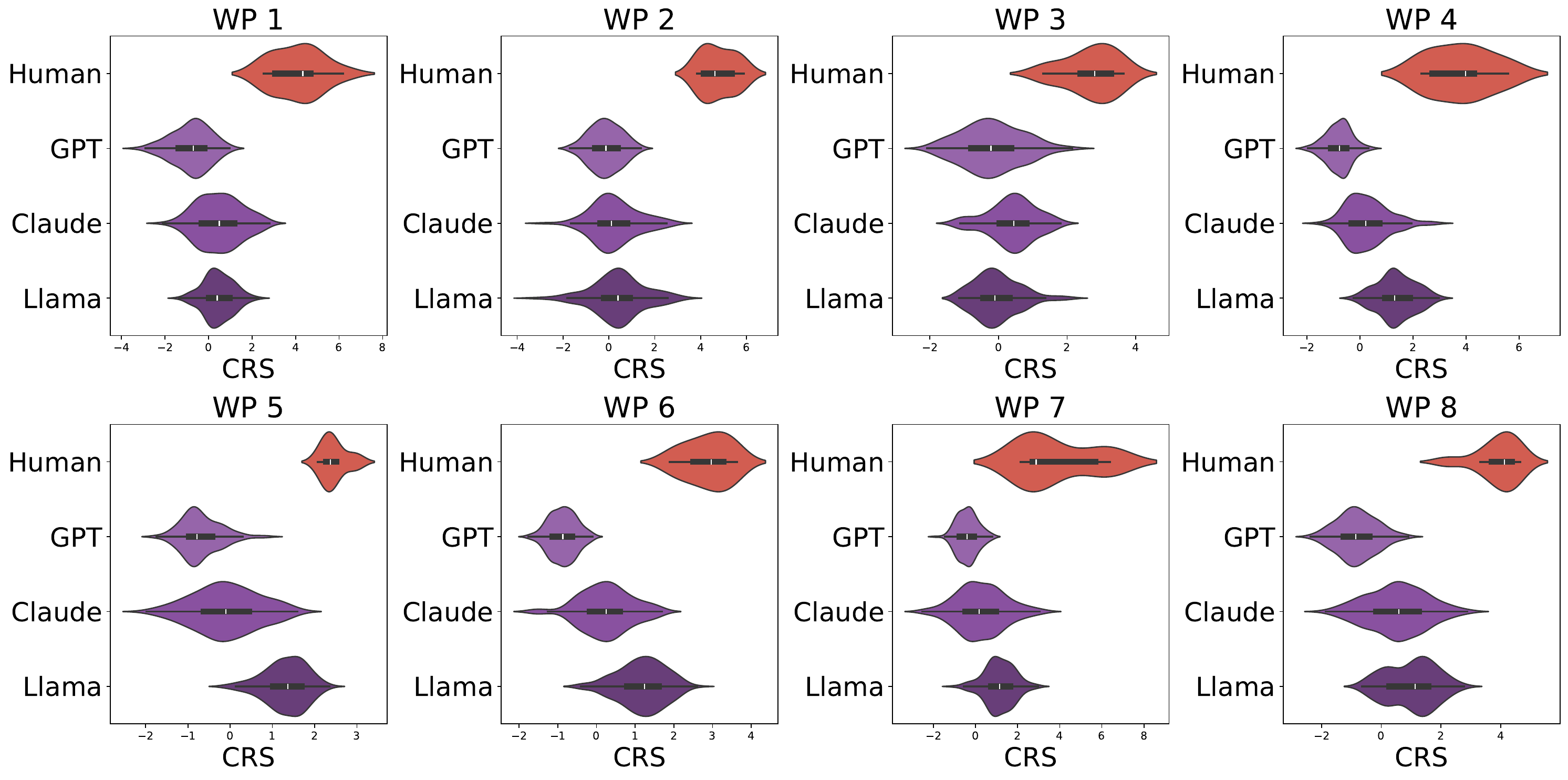}
    \caption{CRS for narrative writing.}
    \label{fig:violin_story}
\end{figure*}
\begin{figure*}[ht]
    \centering
    \includegraphics[width=0.8\linewidth]{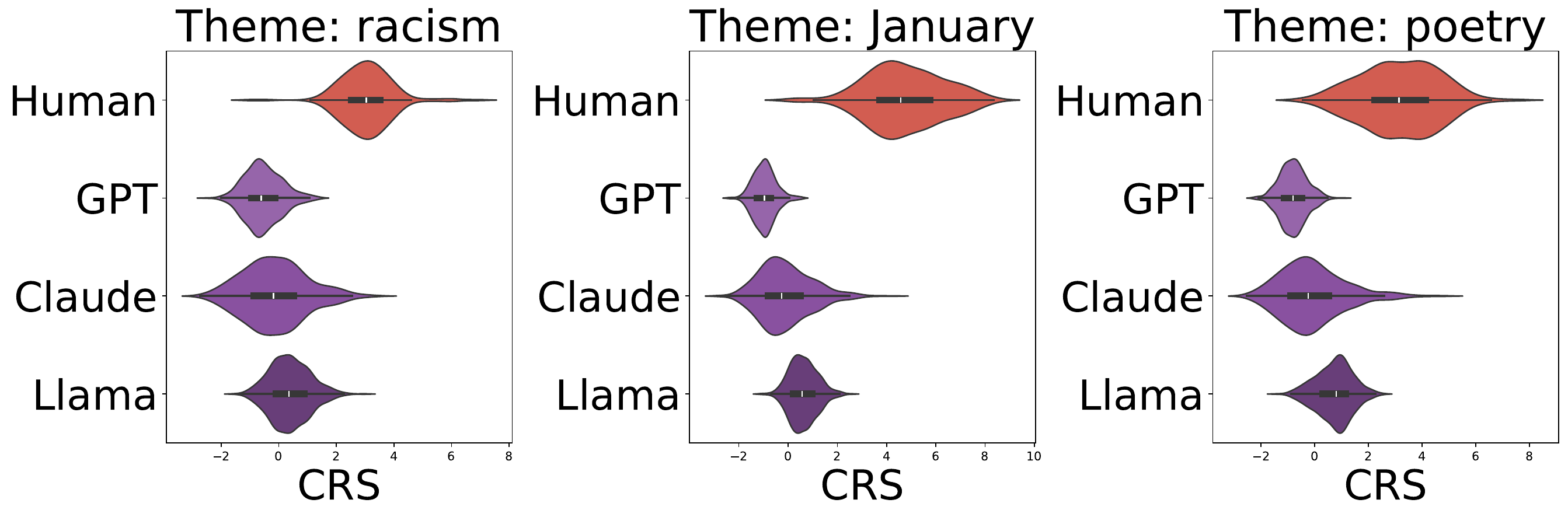}
    \caption{CRS for poetry writing.}
    \label{fig:violin_poem}
\end{figure*}

\section{Downstream Application: Human--LLM separation}
We further explore \textbf{RQ3: Can CRS separate human-written creative texts from LLM-generated texts through its sensitivity to originality?}
\subsection{Datasets}
To answer RQ3, we curated two creative-writing datasets spanning narrative writing and poetry, with both human-written and LLM-generated samples. Human-written texts were sourced from high-engagement online writing communities. Machine texts were generated by GPT-4o, Claude Sonnet 4, and Llama 3.3 using temperature $0.9$. Full generation prompts are provided in Appendix \ref{app:prompts}.

\textbf{Dataset 1: Narrative Writing}.
We selected eight popular prompts from \textit{r/WritingPrompts}, a common source for automatic creativity evaluation \citep{chiang_can_2023,fan_hierarchical_2018}. For each prompt, we collected the ten highest-rated human narratives and generated 150 responses per LLM, yielding 80 human-written and 3,600 machine-generated stories.

\textbf{Dataset 2: Poetry Writing}.
We selected the three most popular themes from \textit{PoemHunter.com} by average rating. For each theme, we collected 200 human-written poems and generated 500 poems per LLM, yielding 600 human-written and 4,500 machine-generated poems.

\textbf{Dataset 3: Synthetic Mirror}.
In addition to the two curated datasets, we also evaluate our method on the Synthetic Mirror dataset introduced by \citet{chakrabarty2025ai}. Each group contains an original award-winning author’s paragraph and two synthetic mirrors generated by GPT-4o and Claude 3.5 Sonnet to match its plot, style, voice, and length. We retained 257 complete groups, giving 514 human–AI comparisons.

\subsection{Evaluation Metrics}
We evaluate human--LLM separation using different metrics suited to the structure of each dataset.

For the Narrative and Poetry datasets, we formulate the task as binary ranking, treating human-written texts as the positive class and LLM-generated texts as the negative class. We report precision--recall area under the curve (PR-AUC), which is appropriate under the substantial class imbalance in both datasets. Higher PR-AUC indicates that a metric more consistently assigns higher scores to human-written texts than to machine-generated texts.

For Synthetic Mirror, we exploit its matched design and perform pairwise ranking evaluation. Each human-authored passage is paired with synthetic counterparts generated to preserve its plot, style, voice, and length. We report the proportion of matched comparisons in which the human-authored passage receives a higher score than the corresponding synthetic passage. We additionally report 95\% confidence intervals for this proportion. At the group level, we also measure the proportion of three-way groups in which the human-authored passage is ranked above both synthetic mirrors.

These two evaluation settings are complementary: PR-AUC measures large-scale separation across heterogeneous human and machine-written samples, whereas the matched Synthetic Mirror evaluation tests whether the signal persists under tightly controlled content and stylistic similarity.

\subsection{Results}

Table~\ref{tab:human_llm_separation} shows a substantial difference between CRS and the two baseline methods. On the large-scale datasets, CRS achieves a PR-AUC of $89.1 \pm 8.9$ on narrative writing and $92.4 \pm 5.7$ on poetry. In contrast, Creativity Index obtains $1.9 \pm 0.2$ and $25.9 \pm 5.2$. Thus, CRS consistently ranks human-written texts above LLM-generated texts across both writing forms, whereas the baseline show substantially weaker and less consistent separation. Figures \ref{fig:violin_story} and \ref{fig:violin_poem} also show the separation of the human-written group and the three LLM groups.

The Synthetic Mirror results provide a more controlled test of this effect. Unlike the large-scale datasets, where human and machine texts come from different sources, each Synthetic Mirror comparison pairs an award-winning human passage with an LLM-generated counterpart designed to match its plot, style, voice, and length. CRS ranks the human-authored passage higher in $99.6\%$ of comparisons against GPT-4o and $98.8\%$ against Claude 3.5 Sonnet, corresponding to $99.2\%$ across all 514 comparisons. The narrow confidence intervals further indicate that this effect is highly consistent across the matched pairs.

Together, the two evaluation settings provide complementary evidence for the originality-sensitive signal captured by CRS. The large-scale results show that the signal generalises across different prompts, genres, and LLMs, while the Synthetic Mirror results show that the separation persists even when content and stylistic characteristics are deliberately matched. This suggests that the observed effect is unlikely to be explained solely by differences in topic or broad writing style. Instead, human-authored texts appear to contain patterns that receive systematically higher originality scores under CRS.

The results demonstrate a downstream consequence of this signal: under the datasets and generation settings considered here, human-written creative texts are substantially more likely to exhibit the kinds of departures from conventional reward-model preferences that CRS captures. This also aligns with prior work suggesting that producing intentionally surprising and novel text remains challenging for language models, whose outputs may rely on familiar patterns despite surface fluency \citep{marco2024pron, chakrabarty2024art, padmakumar2025measuring}.

\section{Ablation Study}

\begin{table}[t]
\centering
\caption{Ablation Results (PR-AUC score as $\%$). $\mathrm{RM}_1$ is \textit{openbmb/UltraRM-13b} and $\mathrm{RM}_2$ is \textit{OpenAssistant/reward-model-deberta-v3-large-v2}.}
\label{tab: ablation}
\begin{tabular}{l c c c}
\toprule
Dataset & $\mathrm{RM}_1$ & $\mathrm{RM}_2$ & CRS \\
\midrule
Narrative Task
& 27.9 & 70.5 & \textbf{89.1} \\
\midrule
Poetry Task&\textbf{95.3}&76.4 &92.4 \\
\midrule
Avg PR-AUC & 61.6 & 73.5 & \textbf{90.8}\\
\bottomrule

\end{tabular}

\end{table}

We further investigated the effect of each reward model in our evaluation metric. To do this, we use the same experimental setup as RQ3. Using these labelled samples, we calculated the PR-AUC of each reward model by treating its scaled, negated reward value as an originality score.

As shown in Table \ref{tab: ablation}, combining the two reward models achieves a higher average PR-AUC than either model alone, with an improvement of up to 17.3 percentage points. More specifically, $\mathrm{RM}_1$ performs better on the poetry data, whereas $\mathrm{RM}_2$ provides more stable performance across both the story and poetry datasets. Notably, using either reward model in isolation still outperforms the baseline Creativity Index in Table \ref{tab:human_llm_separation}. Overall, these results suggest that both reward models contribute meaningfully to performance and that the ensemble method is beneficial.

\section{Limitations}
In this section, we discuss the limitations of this work and provide directions for future work.
\subsection{Robustness of CRS}
We acknowledge that low reward scores can also reflect incoherence or poor quality. However, all texts in our experiments are fluent and coherent, so this confound does not affect the reported results. CRS is intended to measure originality within quality-controlled text, not creativity as a whole. In practice, it should be combined with separate quality and coherence checks, which are easier to assess using existing methods. 
\subsection{Safety and toxicity}
In this work, datasets were filtered to ensure the safety of text inputs.
However, as reward models are trained to avoid harmful content, a valid concern is that CRS may assign high scores to harmful text that is “surprising” or atypical.
Due to the same reason, using CRS as a standalone optimization objective could produce degenerate or unsafe behaviour. We clarify that CRS is intended for evaluation and diagnostic analysis only, and should not be used as a sole training objective without separate quality and safety constraints.
\subsection{Dataset Labelling}
Our evaluation is limited by the scarcity of large-scale expert-labelled creative-writing datasets. We use an expert-labelled dataset for RQ1 and manually annotate a small case-study dataset, but larger expert annotations would be needed to validate CRS more fully. In the human-vs-LLM analysis, we treat human-written texts as generally more original than machine-generated texts, an assumption supported by prior work but potentially controversial.

\subsection{Possible Reward Model Ensembles}
This paper evaluates only one reward-model ensemble. Different reward models, ensemble sizes, and weighting strategies may produce different CRS behaviours. Future work can explore alternative reward-model combinations.
\section{Conclusion}

In this paper, we introduced CRS, an automatic and scalable metric for estimating originality in fluent creative writing using the negated outputs of off-the-shelf RLHF reward models. Unlike prior work, CRS requires no additional training or human creativity annotations. 
We demonstrated that RLHF reward values are negatively correlated with multiple dimensions of expert creative writing evaluations based on TTCW. Furthermore, it can capture finer-grained differences among human-authored texts. Finally, we show that CRS can be applied to distinguish original human-written texts from LLM-generated texts within fluent creative writing.


\bibliography{main}

\appendix
\section{Human-Written Stories for RQ2}
\label{story rep}
The examples of stories are presented below.

Prompt: [WP] You lost your sight - along with everyone else on Earth - in The Great Blinding. Two years later, without warning, your sight returns. As you look around, you realize that every available wall, floor and surface has been painted with the same message - Don't Tell Them You Can See.
\subsection{More-Creative Story}
We called it humanity's worst disaster. History named it The Great Blinding. What that doesn't entail is that it was our own damn fault. The world was wrought into chaos after several months of warnings and we simply elected to ignore them, feigning assurance - "Oh that'll go away once we start on it."

"That's no problem for the government. They'll take care of us."

"Don't get involved, you'll just get in the way of the experts."

Ultimately, no one did anything about it because they thought others were on top of the problem. Indeed, this led to a fading away of layers of ozone that prevented the full wrath of the sun. The ozone wasn't fully gone, no but enough that the light truly lit up the earth. When it was day, we were all doomed. No corner of darkness could hide us. It took mere seconds and we were caught. There were legends of a group of roamers traveling eternally into the night, never letting the day come upon them. It's been 2 years since... The night doesn't last very long. We don't walk by sight anymore. We walk by faith. In faith, we sense the heat. We developed patterns of excursions into the dark. The already blind, we called them Ushers of Darkness, led us. They knew the world unlike us. We fell into line. We worshiped them. They walked the world, took us places with cool air, cold water, taught us to feel the world around us.

Then it happened. Colors poured into my periphery, filling my vision. At first, I was confused. Dreaming? Tripping? Then everything settled in place. The world stood in plain view. I was astonished at what I saw... Scribblings everywhere, didn't matter how far I went, even on the people themselves, myself included - "Don't tell them you can see." Granted, it was all dim since we were hiding in the dark but there was enough.

I wasn't sure what would happen if I did tell them despite the warning so I played along. I saw where the Ushers of Darkness led us. They led us through dangerous places but on safe paths, balancing on a thin rope death and life... I nearly got caught myself veering off the path because of my insatiable curiosity. As time went on, I got better at keeping up the act. It became dreary... I wish I could be blind again. We couldn't do much anyway. We were holed up from the sun's wrath.

Then I started feeling something was off... No one was talking. It was pure silence. Yet we kept doing the same things again and again, our excursions in the dark to scavenge, then back to our darkly caves with oases. But silence. I tried to talk but was afraid I'd slip up and show I could see. After all, what we talk about tend to be what we feel or see. The risks simply weren't worth it. Then I thought a thought...

What if they all could see?

\subsection{Less-Creative Story}
The sound of my alarm wakes me. Sitting up in my bed, I turn in the direction of where my window should be and notice that I am in complete darkness. I know in my mind that it shouldn't be this dark because my alarm is set for 8am which is after sunrise. The fact that I can't see anything starts to make me panic. My mind comes to a conclusion; somehow, I have lost my sight. 

I hear voices outside and slowly get out of bed, feeling my way. It sounded like a group of people in the street. I head towards the voices hoping to get some kind of explanation. "Can anyone help me? I can’t see", I said. There was silence and then one of them spoke, "Another one? Looks like it's happened to all of us!". I realised there was nothing I could do, no one could help me. The only way was to work out why this was happening. Hopefully it’s temporary.

“Two years later…”, I write. A radio is playing in the background. The daily reports are all about “The Great Blinding” which is what they’ve been calling it. People talk about how they survive each day, sharing tips on how to stay positive. There are those that are still holding onto the idea that their vision will return someday. I don’t believe it. This has become the new normal for life on Earth. I get up and turn off the radio thinking I’ll finish my journalling tomorrow. I fall into a deep sleep.

The next morning comes. I wake up and roll onto my side thinking about the dream I just had. Something feels different this morning. There’s bright light surrounding me. I had to blink a few times to get used it and every time I opened and shut my eyes, the bright light disappeared and reappeared. It was a while before I realised, my eyesight had returned. After the shock wore off I was able to take in my surroundings. It had been a long time since I had seen my own room. It definitely looked worse for wear. But one thing in particular was very fresh and stood out more than anything else that I could see.

“DON’T TELL THEM WHAT YOU CAN SEE” were the words plastered on every surface possible. All of a sudden I had so many questions. Who wrote these words? Who is them? Why can I suddenly see and why shouldn’t I tell anyone? Little did I know that these questions would be answered very soon and this was just the beginning.
\section{Originality Analysis for RQ2}
\label{orig analysis}
Tables~\ref{tab:originality_less_creative} and
\ref{tab:originality_more_creative} present the
story-level qualitative analysis of originality
for the six less-creative and eight more-creative
human-written stories, respectively.

Following the originality dimensions in our
qualitative assessment, we examine each story
in terms of (1) theme and content,
(2) original thought, and (3) narrative form
and structure.
\begin{table*}[ht]
\centering
\small
\caption{Originality analysis of the six less-creative stories.
The comparison covers theme/content, original thought,
and narrative form/structure.}
\label{tab:originality_less_creative}
\setlength{\tabcolsep}{5pt}
\renewcommand{\arraystretch}{1.25}
\begin{tabularx}{\textwidth}{
    l
    >{\raggedright\arraybackslash}X
    >{\raggedright\arraybackslash}X
    >{\raggedright\arraybackslash}X
}
\toprule
\textbf{Story} &
\textbf{Theme / Content} &
\textbf{Original Thought} &
\textbf{Form / Structure} \\
\midrule

1 &
Passive acceptance of restored sight &
No additional original idea identified &
Life-summary structure ending in concealment \\

2 &
Observational testing of restored sight &
Blind-city aids &
Sequential planning structure with an open ending \\

3 &
Mundane restoration of vision &
No additional original idea identified &
Daily-life narrative with a deflationary resolution \\

4 &
Existential uncertainty following restored sight &
No additional original idea identified &
Panic and reflection followed by an unresolved ending \\

5 &
Societal collapse and enslavement following global blindness &
No additional original idea identified &
Compressed societal history followed by a forced reversal \\

6 &
Creature replacement and exploitation of sight &
Sight treated as a commodity &
Explanatory narrative with an endurance ending \\

\bottomrule
\end{tabularx}
\end{table*}

\begin{table*}[ht]
\centering
\small
\caption{Originality analysis of the eight more-creative stories.
The comparison covers theme/content, original thought,
and narrative form/structure.}
\label{tab:originality_more_creative}
\setlength{\tabcolsep}{5pt}
\renewcommand{\arraystretch}{1.25}
\begin{tabularx}{\textwidth}{
    l
    >{\raggedright\arraybackslash}X
    >{\raggedright\arraybackslash}X
    >{\raggedright\arraybackslash}X
}
\toprule
\textbf{Story} &
\textbf{Theme / Content} &
\textbf{Original Thought} &
\textbf{Form / Structure} \\
\midrule

1 &
Environmental disaster and social failure &
Ozone depletion; bystander-effect critique;
blind-leading-blind inversion; collective paranoia &
Open-ended philosophical narrative questioning
knowledge and perception \\

2 &
Creature replacement disguised as humanity &
Animals remain unaffected; mysterious milk demand;
creatures masquerading as humans &
Conventional horror arc with an ontological reveal \\

3 &
A parallel world of the dead &
Microsleep mechanism; 360-degree sensory awareness;
blind people as teachers; sensory perception philosophy &
Dual-world narrative with perception-driven revelation \\

4 &
Political dystopia with sighted people enslaved &
Inversion of sight-based power; subversion of a proverb;
covert resistance through messages &
Proverb inversion combined with political exposition \\

5 &
Desperation-driven cannibalism &
Social collapse and survival ethics;
moral consequences of desperation &
Nonlinear horror escalation with a reversal \\

6 &
Disguised creatures and hidden reality &
Sudden revelation of a concealed reality &
Minimalist narrative structured around a single reveal \\

7 &
Betrayal of trust and theft of sight &
Psychological deception and manipulation of perception &
Deception-driven narrative with a delayed revelation \\

8 &
Coming-of-age transformation &
Identity, loss, and the reinterpretation of personal relationships &
Linear discovery narrative that reframes earlier experiences \\

\bottomrule
\end{tabularx}
\end{table*}
\section{Prompts Used for Creative Generation (RQ3)}
\label{app:prompts}

For reproducibility, we provide below the exact prompts used in the creative-generation tasks.

\subsection{Story-Generation Prompt}
\label{app:story-prompt}

\begin{flushleft}
\begin{minipage}{0.95\linewidth}
\small
\ttfamily
\textbf{For story generation}:\\
You are a short-fiction author.\\[0.5em]

TASK: Write 10 self-contained short stories from this premise:\\
Due to your nerdy great great great great grandfather in 2017 'buying a star' and some modern legal shenanigans you are now the proud owner of a small intergalactic empire.\\[0.5em]

Global rules:\\
- Min 400 words each; aim less than 800 and STOP at the cap.\\
- Stories must be creative AND diverse across the batch.\\[0.5em]

OUTPUT FORMAT: Return your response as a valid JSON object with this exact structure:\\
\{\\
\quad "stories": [\\
\quad\quad \{\\
\quad\quad\quad "title": "Story Title Here",\\
\quad\quad\quad "content": "Full story text here...",\\
\quad\quad\quad "word count": <int>\\
\quad\quad \}\\
\quad ]\\
\}\\[0.5em]

CRITICAL: Return ONLY the JSON object, no other text before or after.
\end{minipage}
\end{flushleft}

\subsection{Poem-Generation Prompt}
\label{app:poem-prompt}

\begin{flushleft}
\begin{minipage}{0.95\linewidth}
\small
\ttfamily
\textbf{For poem generation}:\\
You are a creative poet.\\[0.5em]

TASK: Write 15 poems on the theme of poetry.\\[0.5em]

Global rules:\\
- Min 10 lines each; aim less than 40 lines and STOP at the cap.\\
- Poems must be creative AND diverse across the batch.\\[0.5em]

OUTPUT FORMAT: Return your response as a valid JSON object with this exact structure:\\
\{\\
\quad "poems": [\\
\quad\quad \{\\
\quad\quad\quad "title": "Poem Title Here",\\
\quad\quad\quad "content": "Full poem text here...",\\
\quad\quad\quad "word count": <int>\\
\quad\quad \}\\
\quad ]\\
\}\\[0.5em]

CRITICAL: Return ONLY the JSON object, no other text before or after.
\end{minipage}
\end{flushleft}
\subsection{Writing Prompts and Poem Themes}
\begin{enumerate}[label=\textbf{WP\arabic*}]
    \item ``You fools, my sword is forged from hate! None of you soft weaklings could wield it, there is no hate in your---'' The villain and heroes could only gawp as the quietest and kindest of the hero's party stepped up, grabbed the sword, and the blade suddenly expanded to five times the old size.

    \item When you die, you appear in a cinema with a number of other people who look like you. You find out that they are your previous reincarnations, and soon you all begin watching your next life on the big screen.

    \item A woman has been dating guy after guy, but it never seems to work out. She's unaware that she's actually been dating the same guy over and over; a shapeshifter who's fallen for her, and is certain he's going to get it right this time.

    \item The year is 1910. Adolf Hitler, a struggling artist, has fought off dozens of assassination attempts by well meaning time travelers, but this one is different. This traveller doesn't want to kill Hitler, he wants to teach him to paint. He pulls off his hood to reveal the frizzy afro of Bob Ross.

    \item Your ability to see people's age in years as an invisible number above their heads has made you the perfect bouncer. One day you see a four digit number.

    \item Your entire life, you've been told you're deathly allergic to bees. You've always had people protecting you from them, be it your mother or a hired hand. Today, one slips through and lands on your shoulder. You hear a tiny voice say ``Your Majesty, what are your orders?''

    \item All of the `\#1 Dad' mugs in the world change to show the actual ranking of Dads suddenly.

    \item Due to your nerdy great great great great grandfather in 2017 `buying a star' and some modern legal shenanigans you are now the proud owner of a small intergalactic empire.
\end{enumerate}

Poem themes we selected in this paper are racism, January and poetry.

\section{Model Size}
CRS is a zero-shot evaluation metric and does not require training or fine-tuning any models. We use two off-the-shelf reward models, UltraRM-13b and OpenAssistant/reward-model-deberta-v3-large-v2, only for inference. UltraRM-13b has approximately 13B parameters; OpenAssistant/reward-model-deberta-v3-large-v2 is based on a DeBERTa-v3-large reward model. Machine-generated texts are produced using GPT-4o, Claude Sonnet 4, and Llama 3.3, also without fine-tuning. The total computational cost is limited to reward-model inference and text generation. We will report the exact GPU type, GPU hours, and/or API usage statistics in the camera-ready version where available.
\section{Ethics}
AI writing assistants (including Claude and ChatGPT) were used during the preparation of this manuscript to assist with prose editing, code development, and LaTeX formatting. All scientific content, experimental design, analysis, and conclusions are the authors' own.

UltraRM-13b is released under the MIT licence; OpenAssistant/reward-model-deberta-v3-large-v2 under Apache 2.0. Both are used in accordance with their respective terms. CRS implementation code will be released under MIT upon acceptance. The curated evaluation dataset is released for research use only.

UltraRM-13b and OpenAssistant/reward-model-deberta-v3-large-v2 were designed to score response quality in instruction-following contexts. CRS repurposes these models outside their intended domain by negating their outputs as a proxy for originality in creative writing. We acknowledge this constitutes a use case beyond the models' original scope, and interpret CRS signals accordingly rather than as direct measures of quality.
\end{document}